%% file: DuplexBridge.tex
\documentclass[11pt]{article}
\usepackage[preprint]{acl}
\usepackage{times}
\usepackage{latexsym}
\usepackage[T1]{fontenc}
\usepackage{microtype}
\usepackage{booktabs}
\usepackage{amsmath}
\usepackage{amssymb}
\usepackage{graphicx}
\hypersetup{
  pdftitle={DuplexBridge: Enabling Full-Duplex GUI Interaction with Turn-Based Large Multimodal Models},
  pdfauthor={Caoyuan Ma, Zhimin Zhang, Ji Zhao, Taiqiang Wu, Wenzheng Chang, Haiyuan Wan, Shuai Dong, Xuehui Wang, Yongfu Zhu, Wenqi Shao, Yinqiang Zheng}
}
\newcommand{\bridge}{DuplexBridge}
\newcommand{\keep}{\textsc{Keep}}
\newcommand{\hold}{\textsc{Hold}}
\newcommand{\revoke}{\textsc{Revoke}}
\newcommand{\call}{\textsc{Call}}

\title{DuplexBridge: Enabling Full-Duplex GUI Interaction\\with Turn-Based Large Multimodal Models}
\author{
  \textbf{Caoyuan Ma}$^{1,2}$,
  \textbf{Zhimin Zhang}$^{3}$,
  \textbf{Ji Zhao}$^{4,2}$,
  \textbf{Taiqiang Wu}$^{5,2}$,
  \textbf{Wenzheng Chang}$^{2}$,
  \textbf{Haiyuan Wan}$^{6,2}$, \\
  \textbf{Shuai Dong}$^{7,4,2}$,
  \textbf{Xuehui Wang}$^{2}$,
  \textbf{Yongfu Zhu}$^{2}$,
  \textbf{Wenqi Shao}$^{2,\ddagger}$,
  \textbf{Yinqiang Zheng}$^{1,\dagger}$ \\[4pt]
  \normalfont $^{1}$UTokyo,\; $^{2}$JD.COM,\; $^{3}$PKU,\; $^{4}$SII,\; $^{5}$HKU,\; $^{6}$THU,\; $^{7}$FDU \\[2pt]
  \normalfont\small $^{\ddagger}$Project leader,\quad $^{\dagger}$Corresponding author
}

\begin{document}
\maketitle

\begin{abstract}
OpenAI's Skydive streams desktop video and speech to a proprietary GPT planner that required a costly subscription at launch.
Open-source assistants can use cheaper third-party planners, but common turn-based APIs can stream replies without accepting new input during generation.
We introduce \bridge{}, an interaction layer that places a small, fine-tuned native full-duplex model between the client and the planning API.
We decouple continuous observation from on-demand planning. The model watches for progress without repeatedly asking the planner whether to wait, and accepts corrections while the planner works.
We derive supervision from visible results, tool feedback and contrasting instruction histories.
\input{abstract-results}
\end{abstract}

\input{opening}
\input{architecture}
\input{supervision}
\input{experiment}

\input{client-results}

\section{Conclusion}
Full-duplex interaction can be a property of the agent architecture even when the planner works in turns. \bridge{} watches the desktop and handles corrections locally while calling the cloud planner only on demand. On Workday-50, it reaches 98.0\% crossed edit revocation and 92.0\% four-way authorization-and-rescheduling accuracy with zero invalid outputs. Across 92 live AnyDive tasks (DeepSeek V4.1 Flash), it achieves 95.7\% completion (vs.\ 88.0\% AnyDive and 87.0\% async) with zero erroneous deliveries, cuts matched-success calls by 91.5\% vs.\ async and 70.3\% vs.\ AnyDive, and yields the fastest median latency (1.87\,s) with 4.6\% fallback calls. Its five-token control space requires only lightweight fine-tuning, paving the way for compact on-device controllers across more operating systems, audio streams, and desktop workflows.

\clearpage
\input{limits}
\bibliography{sources,dialogue,streaming}
\appendix
\input{training-detail}
\input{diagnostics}
\end{document}

%% file: abstract-results.tex
We evaluate the interaction control layer offline on Workday-50 and end-to-end performance live in AnyDive across 92 tasks (DeepSeek V4.1 Flash). On Workday-50, the controller achieves 49/50 (98.0\%) crossed edit revocations, 23/25 (92.0\%) four-way authorization-and-rescheduling accuracy, and zero invalid outputs. Live in AnyDive, \bridge{} achieves the highest completion rate (95.7\%, 88/92) with zero erroneous deliveries, cuts matched-success planner calls by 91.5\% vs.\ high-speed async polling (2,612 to 223) and 70.3\% vs.\ AnyDive (752 to 223), and achieves the fastest median publish-to-delivery latency (1.87\,s vs.\ 1.99\,s async and 5.24\,s AnyDive) with only 4.6\% host-fallback calls.

%% file: opening.tex
\section{Introduction}

OpenAI's Skydive lets a user change course while a desktop assistant works by streaming desktop video and speech to a proprietary GPT planner, requiring a ChatGPT Pro (US\$100/month) or Business Premium subscription at launch \citep{skydive,protiers}.

Open-source assistants (Open Skydive, MiniSkydive, AnyDive) let users avoid costly proprietary omni models; yet because current open-source omni models still lag in computer-use (CUA) planning, users continue to rely on strong, cost-effective third-party cloud planners---such as DeepSeek, MiniMax, and Moonshot \citep{openskydive,sky,anydive,deepseekapi,minimaxapi}. However, these mainstream APIs remain strictly turn-based: while the client keeps watching the desktop and interrupting execution, the remote LMM streams replies without accepting a new image or instruction mid-call.

We introduce \bridge{}, a continuous interaction layer between the client and planning API. A small, fine-tuned full-duplex model decides \emph{when to call} and \emph{whether pending work remains authorized}, handing revised requests back to the planner, which decides \emph{what to do}.

Consider a user asking the assistant to fetch mail and forward \texttt{Q4\_draft} to Finance once the inbox loads. Pressing Get Mail takes milliseconds, whereas syncing takes seconds. Polling the remote planner on every capture wastes a call per frame; instead, the controller watches the progress bar silently and calls once the inbox refreshes---or replans if a missed click leaves the screen unchanged.

\begin{figure*}[t]
  \centering
  \includegraphics[width=\textwidth]{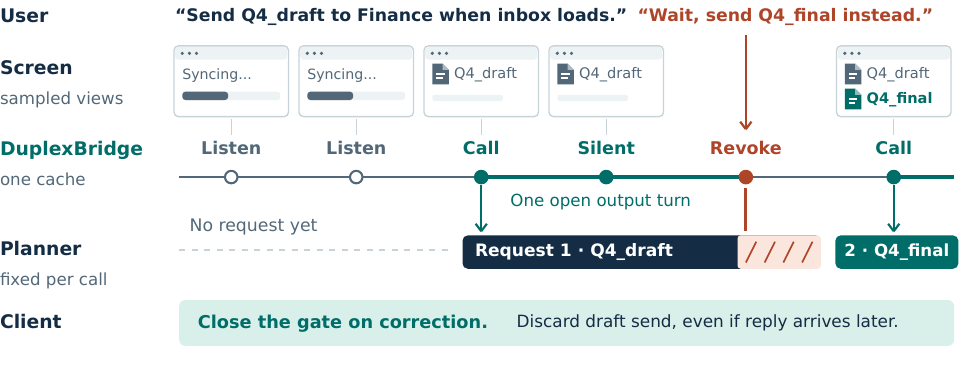}
  \caption{Changing the target mid-call. The controller listens while the inbox syncs, opens a turn when \texttt{Q4\_draft} appears, and reads the correction in that same turn. The client closes the gate; the controller revokes the draft request and calls again once \texttt{Q4\_final} arrives.}
  \label{fig:flow}
\end{figure*}

In the same workflow, the user may change course mid-request (Figure~\ref{fig:flow}). Once \texttt{Q4\_draft} appears and the planner drafts the send action, the user may interject, ``Wait, send \texttt{Q4\_final} instead.'' The assistant must withhold the pending action and watch for \texttt{Q4\_final}, whereas a confirmation at the same instant should let it proceed; blind interruption loses that distinction. Together, silent waiting and mid-flight revision expose a core mismatch: desktop interaction unfolds continuously, whereas mainstream cloud LMM APIs only accept discrete, turn-based calls.

Existing open-source projects (Open Skydive, MiniSkydive, AnyDive) attempt to bridge this gap at the harness layer via asynchronous loops and client-side interruption over turn-based APIs \citep{openskydive,sky,anydive}. Yet harness-level polling is not genuine full-duplex interaction and suffers from three practical bottlenecks: (i) when screen capture outpaces application launch or rendering, cloud LMMs untrained on dense transitional frames become confused; (ii) streaming high-FPS screenshots over long-horizon tasks rapidly bloats the context window, often degrading accuracy below clean turn-based planning; and (iii) round-tripping every frame over the network incurs unavoidable transport latency while driving up API costs. These constraints call for a lightweight, \emph{on-device} interaction layer sitting directly beside the user's desktop. Our key insight is that \emph{full-duplex interaction can be a property of the agent architecture even when the planner is turn-based}. We make four contributions:
\begin{enumerate}\setlength{\itemsep}{0pt}\setlength{\parskip}{0pt}\setlength{\topsep}{2pt}
  \item \textbf{Architecture.} We are the first to propose an intermediate full-duplex interaction controller decoupling continuous observation and interruption handling from on-demand turn-based planning.
  \item \textbf{Data pipeline.} We build a supervision pipeline from visible results, tool feedback, and contrasting instruction histories without ideal planner demonstrations.
  \item \textbf{Duplex controller model.} We fine-tune a native full-duplex model to initiate calls and handle mid-turn updates within one output turn, enforced by a versioned gate.
  \item \textbf{Evaluation.} We introduce \textbf{Workday-50} to benchmark controllers offline (98.0\% crossed revocation, 92.0\% four-way auth+rescheduling) and evaluate \bridge{} live in AnyDive across 92 OSWorld, SQA, and mail tasks, achieving 95.7\% completion while cutting matched-success planner calls by 91.5\% vs.\ high-speed async polling and 70.3\% vs.\ AnyDive.
\end{enumerate}

\section{Related Work}

\paragraph{Full-duplex interaction and delegation.}
Incremental dialogue systems revise interpretations mid-utterance \citep{incremental}. Moshi models overlapping speech \citep{moshi}, MiniCPM-o~4.5 interleaves multimodal input with ongoing responses \citep{minicpm}, and overlap can signal interruption or feedback \citep{overlap,omniinteract}. Skydive Duo connects a frozen LLM to a speech tower via internal differentiable latent projections requiring white-box weight access \citep{skydiveduo}, while Realtime-Venus pairs duplex interaction with asynchronous delegation \citep{venus}. In contrast, \bridge{} operates strictly outside unchanged, black-box turn-based planning APIs for desktop GUI execution, where results appear silently and pending replies can alter files.

\paragraph{When to respond.}
Streaming VLMs learn speaking timing from video and text \citep{videollm,duet}. Benchmarks test waiting for evidence \citep{ovo}, distinguishing triggers from near misses \citep{interactionbench,livepro}, timing tool use \citep{interactscope}, and updating standing requests \citep{ipi,vibe}. We ask how one stream controls both request initiation and reply authorization.

\paragraph{Correcting work in progress.}
Dialogue repairs depend on prior commitments \citep{corrections,smcalflow,repairs}. Asynchronous agents speculate on tool calls \citep{spec} or revise actions as environments shift \citep{clocks}. MiniSkydive interrupts execution on speech \citep{sky}; AnyDive's Windows client pauses while typing and replans on submission \citep{anydive}; Valen-CUA adds intent classification and action review \citep{valencua}. Our authorization unit is a pending request, decided before the first action arrives.

\paragraph{Evaluating desktop agents.}
GUI agent work spans screen understanding \citep{screenai}, action prediction \citep{mind2web,uitars}, and task completion on web, mobile, and desktop \citep{visualweb,androidworld,osworld}, with WebLINX and DeskCraft adding human collaboration \citep{weblinx,deskcraft}, and InterruptBench and DuplexGUI probing mid-execution changes \citep{interrupt,duplex}. We trace updates end-to-end through the client, separating whether the interaction layer accurately recognizes and routes a correction from whether downstream planning and execution fulfill the revised goal.

%% file: architecture.tex
\section{DuplexBridge}
\label{sec:method}

\subsection{Problem formulation}

A turn-based planner sees a fixed dialogue and screenshot for each request $q$. Even a streaming reply cannot incorporate a later correction. Sending every observation as a new request would repeatedly ask the planner whether to wait. We instead learn a controller that decides when the planner is needed and whether its pending work may still take effect.

Let $e_i$ be a screen, user message or client notification, and $y_i$ the controller's output. Given $H_i=(e_1,y_1,\ldots,y_{i-1},e_i)$, the policy $p_\theta(y_i\mid H_i)$ faces two decisions:
\begin{equation}
\begin{aligned}
 \text{Handoff: } &\{\textsc{Listen},\call\},\\
 \text{Authorization: } &\{\keep,\hold,\revoke\}.
\end{aligned}
\end{equation}
An available client needs a handoff decision on each screen. A message arriving while $q$ is pending requires authorization. Revocation returns the controller to the first problem: when monitoring exports, ``I meant B'' invalidates a report on A, but warrants a new call only once B is visible.

The goal is to satisfy the latest request without carrying out superseded work, using fewer remote calls for comparable outcomes. Crucially, the controller's action space is strictly bounded to these five control tokens and never predicts low-level desktop actions: a \call{} proposes a handoff, the client decides whether to send it, and the cloud planner decides what to do. Because this control space is compact, lightweight fine-tuning suffices today, and the same architectural boundary makes it feasible to compress future controllers to hundreds of megabytes for fast, low-cost on-device deployment.

\subsection{Full-duplex control}

The client keeps sampling during planning and execution. Crucially, the controller itself must be a \emph{native full-duplex} model: a conventional turn-based VLM would either re-encode growing multi-frame histories on every 500\,ms capture or remain unable to absorb mid-turn user corrections during generation. We therefore adapt MiniCPM-o~4.5 \citep{minicpm}, a native duplex model with an 8B language decoder, where each chunk boundary admits the next event and a separate token ends the turn. The persistent attention cache $K$ evolves incrementally as
\begin{align}
 K_i^- &= \mathrm{prefill}(K_{i-1},e_i),\\
 (y_i,K_i)&=\mathrm{generate}_{\theta}(K_i^-).
\end{align}
The controller retains its cache across calls, while AnyDive supplies the dialogue and current screen to the remote planner on each new call, preserving recent tool calls and results within the same planning loop.

\paragraph{Handoff.}
The listen token consumes a frame locally. A \call{} ends the chunk, \emph{leaving the turn open}. The client sends the request if still needed and current.

\paragraph{Observation during work.}
During a request, a screen normally elicits a silent chunk without ending the turn. A notification that tools finished or the planner asked to wait ends the turn. The client is free again, but the application may still be loading. The controller can listen until a result or error appears.

\paragraph{Authorization.}
A message can enter the open turn before the next screen. The controller can \keep{} the request, \hold{} it for clarification, or \revoke{} it via \texttt{Cancel}. Revocation ends the turn. The client signals retirement and, on the next \call{}, starts a new planning loop with the original instruction and all user updates in order.

\subsection{Versioned execution gate}

The client closes a gate as soon as it registers a user message. Waiting for the model to predict an interruption before closing the gate would leave a race: the planner might finish first. We instead wait for the model to authorize continuation. Messages take priority over new screens at chunk boundaries. An unrecognized authorization leaves the gate closed.

Each user message increments a revision $r$. The active request starts with approval for its current revision. Write $a(q)=\bot$ for a closed gate. A reply may proceed through a delivery or action check only when
\begin{equation}
 q=q_{\rm active}\quad\text{and}\quad a(q)=r.
\end{equation}
A current \keep{} restores approval; a late decision for an earlier revision cannot. A \revoke{} aborts the local turn and discards its pending result. The service may still finish computing it. As in validation before commit \citep{kung}, the check separates the time a result is prepared from the time it may take effect.

We install the gate in AnyDive before consuming a reply and around the client's inspection and approval steps for each action. The client's own safety checks still apply. A request can be valid and its proposed action wrong. Likewise, retirement stops future use of a reply but cannot undo a keystroke the operating system has already received.

%% file: supervision.tex
\subsection{Data pipeline for continuous training streams}

\begin{figure*}[t]
  \centering
  \includegraphics[width=\textwidth]{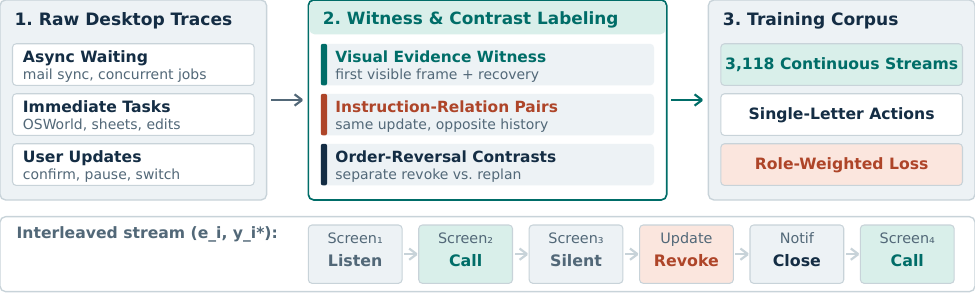}
  \caption{The \bridge{} data pipeline. Raw desktop recordings across asynchronous waiting, immediate tasks, and mid-flight updates are aligned with offline visual witnesses and counterfactual contrasts to form interleaved full-duplex training streams, supervised with role-balanced loss.}
  \label{fig:pipeline}
\end{figure*}

Figure~\ref{fig:pipeline} illustrates our three-stage data pipeline, which converts raw desktop recordings into interleaved event--output streams $(e_i,y_i^*)$. Each stream follows a task beyond its first call whenever subsequent observations exist, supervising \emph{when} planning is needed and \emph{which} pending work remains authorized without requiring optimal click demonstrations.

Returning to the mail workflow from Section~1, the initial inbox screen warrants \call{}, screens arriving during execution receive silent chunks, and a tool-completion notification closes the control turn. Keeping that notification in sequence lets the model distinguish mid-request silence from post-action waiting: subsequent loading screens still warrant \textsc{Listen}, whereas a refreshed inbox or error dialog warrants another \call{}. Around this sequence template, we synthesize four complementary supervision signals:

\paragraph{Visual evidence timing.}
For asynchronous jobs---including concurrent document exports, terminal tests, and dashboard runs---we locate the exact first screen that visually supports the requested output. Because a file can exist on disk before the desktop UI refreshes, we align export events with the rendered filename and size via independent offline readback, and use visible summaries or completion indicators for terminals and dashboards. Repeated frames and unrelated progress are labeled \textsc{Listen} until the target appears (\call{}). We also simulate planner wait replies while evidence remains visible to supervise follow-up calls, and inject loss-masked premature calls to teach returning to \textsc{Listen} when evidence is still absent.

\paragraph{Immediate vs.\ gated starts.}
For tasks that can begin immediately (spreadsheet editing, JFLEG text edits \citep{jfleg}, SQuAD reading tasks \citep{squad}, and folder queries), we align recorded planner requests with their triggering screens, using successful traces for post-action resumption and unsuccessful traces solely for initial starts. To prevent the controller from firing blindly on every open window, we also pair real OSWorld Writer and Impress views \citep{osworld} with instructions prepended by a requirement to await confirmation, flipping the target label on the exact same screen from \call{} to \textsc{Listen}.

\paragraph{In-flight authorization.}
To supervise \keep{}, \hold{}, and \revoke{} without lexical shortcuts, we construct contrasting instruction pairs where the \emph{same} follow-up message carries opposite intent depending on the initial request (e.g., an update to keep changes confirms a save request but supersedes a discard request). Updates are placed inside simulated pending requests and timestamped replay prefixes; whenever a revision alters the downstream action path, we truncate original-path screens after revocation.

\paragraph{Post-correction resumption.}
Revoking a stale request does not by itself tell the controller whether to replan immediately or wait. For concurrent target switches, we pair identical switch instructions across reversed arrival orders: when the revised target is already on screen, the controller must \call{} immediately after revocation; otherwise it must \textsc{Listen} until the revised target appears.

\subsection{Training the controller}
\label{sec:data}

We mix short contrasts and complete streams in a single training run of \textbf{3,118 training} and \textbf{722 validation} continuous streams (Table~\ref{tab:data}). We fit rank-16 LoRA adapters \citep{lora} (6.82M trainable parameters) in the final 16 layers of the frozen pretrained decoder, unifying semantic decisions into single-letter constrained outputs (\texttt{A}=Call, \texttt{B}=Keep, \texttt{C}=Hold, \texttt{D}=Cancel, alongside native listen/silence tokens) with valid-option decoding constraints and parsing retry. To prevent frequent repeated frames from dominating rare decisions such as revocation, we normalize token weights $w_{ij}$ within each stream $i$.

We then group tokens by control role and source. For group $g$ with mass $\pi_g$ and token loss $\ell_{ij}=-\log p_\theta(s_{ij}\mid s_{i,{<j}})$, we minimize
\begin{equation}
 \mathcal L=\sum_g \pi_g
 \frac{\sum_{(i,j)\in g} w_{ij}\ell_{ij}}
      {\sum_{(i,j)\in g} w_{ij}}.
\end{equation}
Listening, initial calls, subsequent calls and protocol maintenance each receive one fifth of the weight; the remaining fifth is split equally across the three authorization decisions. Denominators are fixed over the training set, preserving chronological order within streams without duplicating rare examples.

\begin{table}[t]
\centering
\caption{Continuous interaction streams used in the single unified training run (3,118 train / 722 validation). Derived histories can share desktop recordings while keeping document pairs disjoint across splits.}
\label{tab:data}
\small
\begin{tabular*}{\columnwidth}{@{\extracolsep{\fill}}lrr@{}}
\toprule
Source category & Train & Val.\\
\midrule
SQA export \& switch histories & 1,344 & 224\\
File-export monitoring \& contrasts & 617 & 198\\
Terminal \& dashboard jobs & 488 & 153\\
Contrasting authorization updates & 336 & 32\\
Office editing \& workflow traces & 285 & 103\\
Claws Mail asynchronous retrieval & 48 & 12\\
\midrule
\textbf{Total continuous streams} & \textbf{3,118} & \textbf{722}\\
\bottomrule
\end{tabular*}
\end{table}

\paragraph{Selection and replay.}
Training and validation share no identical screenshot or initial message. We train for four epochs on five RTX 5090 GPUs, select epoch three on validation replay (\textbf{96.1\%} pass rate; Appendix~\ref{app:training}), and freeze that single adapter for all offline and live evaluations. Free replay stops at the first divergence so subsequent feedback never presupposes an unmade call.

\subsection{From decisions to evaluation}

We vary one part of $H_i$ so that the correct decision reverses. Equal-length visual pairs rule out counting frames. Identical updates following different requests rule out relying on the last message alone. Both branches must pass, including the initial call.

We branch only at states consistent with both histories. Two proposed rates can share a selected cell before typing, but would leave different values on screen afterward. We replay each history from the start, letting the controller generate its own outputs. This preserves the consequences of earlier decisions: a controller that never calls cannot earn credit for revoking a simulated request.

Only live execution shows whether a correction reached the planner or an obsolete action reached the desktop. We trace both in the same client and check delivery against the latest instruction. We match the planner and capture rate, but matching transmission times would remove the scheduling effect we want to measure.

Early failures can also reduce calls. Let $S$ be the set of tasks completed in both modes and $N_m(t)$ count actual transmissions for task $t$ in mode $m$, including revoked requests. The relative reduction is
\begin{equation}
 1-\frac{\sum_{t\in S} N_{\rm bridge}(t)}
          {\sum_{t\in S} N_{\rm direct}(t)}.
\end{equation}
We also report totals over all assigned tasks.

%% file: experiment.tex
\section{Experimental Setup}
\label{sec:setup}

\begin{figure*}[t]
  \centering
  \includegraphics[width=\textwidth]{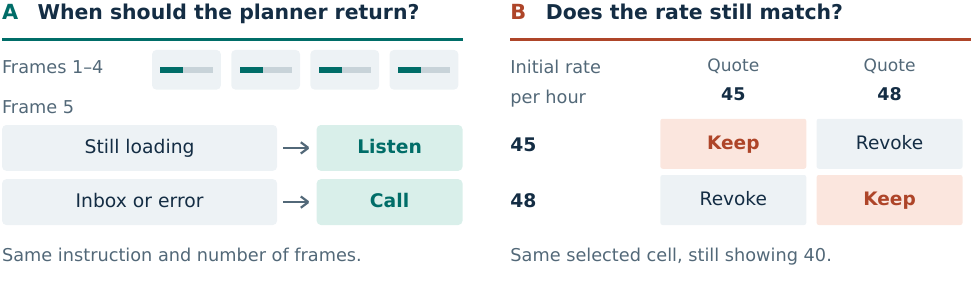}
  \caption{Two Workday-50 decisions. Left: after four identical observations across branches, the fifth view determines whether to call. Right: the same editing rate confirms one pending change and supersedes another. Cells show required decisions, not predictions. We abbreviate the instructions.}
  \label{fig:contrasts}
\end{figure*}

\subsection{Workday-50: evaluating the controller}

An assistant that never reaches a cell cannot respond to a correction there. We introduce Workday-50 to test controllers at matched points in 50 desktop tasks across seven applications. We record verified reference actions and replay the screens with scripted English messages. The controller must initiate each request before we simulate work in progress. No planner runs during replay.

\paragraph{Visual evidence.}
Ten mail tasks test when to resume after starting retrieval. We also branch after four loading frames: the fifth shows continued loading or the recorded inbox or error (Figure~\ref{fig:contrasts}). Four uninterrupted edits test whether the controller calls to verify the result.

\paragraph{Dialogue history.}
For 36 edits we pair continuations requiring opposite decisions, including eight pairs with a pause. In 25 scenes we can also vary the initial request before typing. We cross two requests with two updates on the same screen. Each update confirms one request and replaces the other. We score all four decisions together and separately check for a new call after revocation.

For replacement edits, a new call must follow within four observations of the current screen. The 206 streams share 50 scenarios (full breakdown in Appendix~\ref{app:diagnostics}).

\subsection{Three-arm live evaluation in AnyDive}

We evaluate end-to-end performance in AnyDive on Linux X11 using the same \texttt{deepseek-v4.1-flash-1214} planning service, tool schema, client preferences, and 500\,ms capture clock across 92 tasks:
\begin{enumerate}\setlength{\itemsep}{0pt}\setlength{\parskip}{0pt}\setlength{\topsep}{2pt}
  \item \textbf{AnyDive:} the official production AnyDive Pilot loop, which uses built-in rules to conservatively pace asynchronous planner invocations.
  \item \textbf{High-Speed Async:} lifts those rule-based pacing constraints and dispatches concurrent planner calls at the fixed 2\,Hz (500\,ms) capture rate without an intermediate controller.
  \item \textbf{\bridge{}:} the same client equipped with our single frozen duplex controller (3,118 training streams, 96.1\% validation replay pass rate) and versioned execution gate, paired with first-request pass-through and a \textbf{15\,s} safety fallback (ablated against a tighter 4\,s fallback).
\end{enumerate}

We remove arbitrary short task cutoffs (16\,s / 45\,s) and extra request/action caps, allow up to 180\,s per API call with automatic transient-error retries, decouple user-update timing from the first API call, and verify window focus before submission. We measure responsiveness via \emph{publish-to-delivery latency}---the elapsed time from when the target file first becomes visible on screen to final answer delivery.

\paragraph{Monitoring (82 tasks) and mail retrieval (10 tasks).}
We evaluate 26 OSWorld pairs \citep{osworld} (52 tasks: 13 silent, seven switches, six confirmations in both arrival orders) and 12 SQA table pairs \citep{sqa} (30 tasks: both switch orders plus six confirmations), totaling 82 monitoring tasks (38 target switches). In ten Claws Mail tasks (scikit-learn release notes), a local POP3 server delays responses by 1.75--5.25\,s and injects temporary errors on five tasks.

\input{client-table}

%% file: client-table.tex
\begin{table*}[t]
\centering
\caption{End-to-end AnyDive evaluation across 92 live tasks using DeepSeek V4.1 Flash and a 500\,ms capture clock. \bridge{} (15\,s default fallback) outperforms all baselines across completion, API call volume, and publish-to-delivery latency, while relaxing fallback from 4\,s to 15\,s cuts fallback share from 47.6\% to 4.6\%.}
\label{tab:live}
\footnotesize
\setlength{\tabcolsep}{3pt}
\begin{tabular*}{\textwidth}{@{\extracolsep{\fill}}lrrrrr@{}}
\toprule
Metric / Task Subset & Tasks & AnyDive & High-Speed Async & \bridge{} (4\,s) & \textbf{\bridge{} (15\,s)} \\
\midrule
OSWorld file monitoring & 52 & 41/52 (78.8\%) & 40/52 (76.9\%) & 43/52 (82.7\%) & \textbf{48/52 (92.3\%)} \\
SQA table monitoring & 30 & 30/30 (100\%) & 30/30 (100\%) & 30/30 (100\%) & \textbf{30/30 (100\%)} \\
Claws Mail retrieval & 10 & 10/10 (100\%) & 10/10 (100\%) & 10/10 (100\%) & \textbf{10/10 (100\%)} \\
\quad \emph{Target-switch subset} & \emph{38} & \emph{38/38} & \emph{38/38} & \emph{38/38} & \emph{\textbf{38/38}} \\
\midrule
\textbf{Overall completion} & \textbf{92} & 81/92 (88.0\%) & 80/92 (87.0\%) & 83/92 (90.2\%) & \textbf{88/92 (95.7\%)} \\
Erroneous deliveries & 92 & 0 & 0 & 0 & \textbf{0} \\
\midrule
Total planner API requests & 92 & 1,764 & 6,091 & 1,473 & \textbf{696} \\
Matched-success API requests & 77 & 752 & 2,612 & 521 & \textbf{223} \\
Call reduction vs.\ baseline (matched) & 77 & $-70.3\%$ & $-91.5\%$ & $-57.2\%$ & \textbf{default} \\
Publish-to-delivery median latency & 67 & 5.24\,s & 1.99\,s & 3.17\,s & \textbf{1.87\,s} \\
Host fallback share of requests & 92 & --- & --- & 47.6\% (701) & \textbf{4.6\% (32)} \\
\bottomrule
\end{tabular*}
\end{table*}

%% file: client-results.tex
\section{Results and Analysis}
\label{sec:live}

\begin{figure*}[t]
  \centering
  \includegraphics[width=\textwidth]{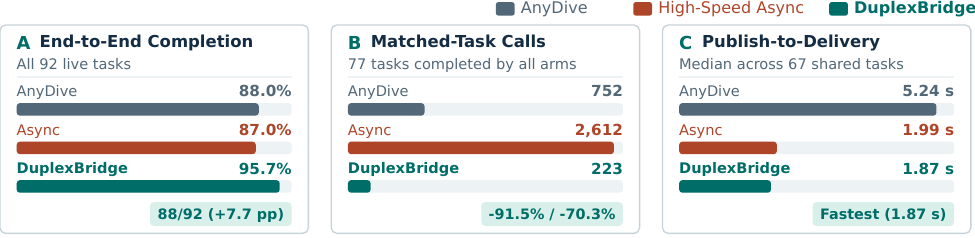}
  \caption{End-to-end evaluation in AnyDive across 92 live tasks (DeepSeek V4.1 Flash, 15\,s default fallback). \bridge{} simultaneously achieves \textbf{A:} the highest completion rate (95.7\%, 88/92), \textbf{B:} 91.5\% fewer matched-task planner calls than high-speed async polling and 70.3\% fewer than AnyDive (223 vs.\ 2,612 / 752), and \textbf{C:} the fastest median publish-to-delivery latency (1.87\,s vs.\ 1.99\,s async and 5.24\,s AnyDive).}
  \label{fig:results}
\end{figure*}

\begin{figure*}[t]
  \centering
  \includegraphics[width=\textwidth]{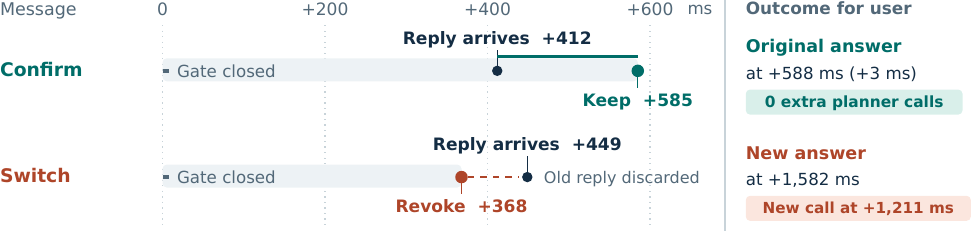}
  \caption{Two live SQA interactions ($t=0$ at update registration, $\approx 1$\,ms post-dispatch). Shading ends at authorization; the right column shows delivery time.}
  \label{fig:gate}
\end{figure*}

\subsection{Context-dependent decisions in Workday-50}

Across all 206 official Workday-50 replays across seven desktop applications---covering state-modifying document, spreadsheet, slide, and mail-draft edits with zero host fallback---our frozen controller produces \textbf{zero invalid outputs}. On visual timing, it initiates \textbf{50/50} tasks, stays silent through all \textbf{90/90} mail-loading frames, and passes \textbf{10/10} equal-length visual reversals. On dialogue history, it handles \textbf{8/8 (100\%)} pauses, resolves \textbf{28/36 (77.8\%)} natural-language authorization pairs, and completes \textbf{25/31 (80.6\%)} post-switch reschedulings. On the hardest crossed-history test---where the \emph{same} update confirms one pending edit and supersedes another---\bridge{} achieves \textbf{49/50 (98.0\%)} crossed edit revocations and \textbf{23/25 (92.0\%)} full four-way authorization-and-rescheduling groups (full breakdown in Appendix~\ref{app:diagnostics}).

\subsection{End-to-end evaluation in AnyDive}

Table~\ref{tab:live} and Figure~\ref{fig:results} report full live performance across all 92 tasks (52 OSWorld, 30 SQA, 10 Claws Mail) with DeepSeek V4.1 Flash.

\paragraph{Consistent gains across completion, cost, and latency.}
\bridge{} (15\,s default) outperforms both baselines on every primary axis:
\begin{itemize}\setlength{\itemsep}{0pt}\setlength{\parskip}{0pt}\setlength{\topsep}{2pt}
  \item \textbf{Completion:} \textbf{95.7\% (88/92)} vs.\ 88.0\% (81/92) AnyDive and 87.0\% (80/92) High-Speed Async, including \textbf{48/52} on OSWorld, 30/30 on SQA, 10/10 on Claws Mail, and 38/38 on target switches, with \textbf{zero erroneous deliveries}. All four remaining misses (Tasks 30, 34, 46, 50) exhausted the planner's token budget after \bridge{} had already delivered 84 of 85 winning requests containing the visible target, pointing to upstream wait loops rather than controller failure.
  \item \textbf{API efficiency:} Total requests drop to \textbf{696} (\textbf{$-60.5\%$} vs.\ 1,764 AnyDive; \textbf{$-88.6\%$} vs.\ 6,091 Async). On the 77 tasks completed by all arms, calls drop to \textbf{223}---\textbf{$-70.3\%$} vs.\ AnyDive (752) and \textbf{$-91.5\%$} vs.\ High-Speed Async (2,612, an $11.7\times$ reduction).
  \item \textbf{Responsiveness:} On the 67 shared monitoring successes, median publish-to-delivery latency is \textbf{1.87\,s}, beating both AnyDive (5.24\,s) and High-Speed Async (1.99\,s) at less than one-tenth of async's API traffic.
\end{itemize}

\paragraph{Fallback ablation (4\,s vs.\ 15\,s) isolates the learned controller's contribution.}
Relaxing the host safety fallback from 4\,s to 15\,s slashes fallback share from \textbf{47.6\%} (701/1,473) to just \textbf{4.6\%} (32/696: 14 silent + 18 in-flight), with \textbf{82.2\%} directly triggered by the learned controller (475 active + 97 delayed) and \textbf{13.2\%} from first-request pass-through (92 calls; \textbf{95.4\%} non-fallback overall). Frame-by-frame auditing finds \emph{zero} cases where a target appeared, the model finished deciding, and fallback was needed to recover a missed call. Instead of hurting performance, relaxing fallback cuts total calls by \textbf{52.7\%} (1,473 $\to$ 696), trims publish-to-delivery latency (3.17\,s $\to$ 1.87\,s), and raises completion from 90.2\% to \textbf{95.7\%}---indicating that the tight 4\,s timer had been interrupting the model's own correct silent waiting.

\subsection{In-flight gating and autonomous mail recovery}

Figure~\ref{fig:gate} illustrates the versioned gate in action: on confirmation, a reply arriving at $+412$\,ms is held until \keep{} at $+585$\,ms and delivered \textbf{3\,ms later} with zero extra calls; on a switch, \bridge{} revokes in \textbf{368\,ms}, discards the late reply, and re-calls at $+1,211$\,ms. On the ten Claws Mail tasks (1.75--5.25\,s POP3 delays and 50\% transient errors), all arms achieve \textbf{10/10} completion; on representative Task 90 (PR \#26335), \bridge{} delivers in \textbf{9.07\,s} with \textbf{4 calls} vs.\ 138.08\,s / 5 calls for AnyDive and 8.09\,s / 13 calls for Async.

%% file: limits.tex
\section*{Limitations}

\paragraph{Platform, modalities, and edge deployment.}
Hardware constraints limited our live evaluation to Linux X11 with one primary turn-based planner service (\texttt{deepseek-v4.1-flash-1214}) and scripted English text updates rather than live audio streams. Our current prototype runs an 8B duplex backbone on a single RTX 5090; while the five-token control space makes sub-gigabyte edge compression feasible, actual end-to-end cost depends on deployment hardware and cloud token pricing. Extending \bridge{} to Windows and macOS, collecting native speech/audio streams, covering broader applications, and compressing the controller to hundreds of megabytes are key priorities for future work.

\section*{Ethics Statement}

We conduct all experiments on isolated desktops using public materials, synthetic business records, and scripted commands. Because continuous screen observation in personal deployments could expose sensitive on-screen content to local controllers or remote planners, production systems should provide explicit user controls over capture scope, retention, and immediate manual override. Any redistribution of recorded desktop traces requires separate privacy and licensing review.

%% file: training-detail.tex
\section{Training and Controller Interface}
\label{app:training}

\paragraph{Observable information.}
The controller reads one event at a time: screen images, user messages prefixed by \texttt{[User request]} or \texttt{[User update]}, and client transition notifications (e.g., ``Planner asked to wait. Ready for another observation.''). The controller never receives timers, filesystem filenames, screen-difference masks, success indicators, or the planner's hidden state.

\paragraph{Constrained single-letter control interface.}
To eliminate formatting errors during continuous streaming, we unify all semantic control outputs into single uppercase letters (\texttt{letters-v1}): on a screen observation, \texttt{A} denotes \call{} while native listen/silence tokens denote waiting; on a user update inside an open output turn, the controller chooses exactly one of \texttt{B} (\keep{}), \texttt{C} (\hold{}), or \texttt{D} (\revoke{}, followed by the native turn-end token). At inference time we apply valid-option decoding constraints and parsing retry, yielding zero invalid outputs across all 206 official Workday-50 replays.

\paragraph{Visual input and context window.}
The frozen image encoder produces 64 visual vectors per screen, augmented with up to four spatial tiles (64 vectors each) on the first image and whenever encoded image bytes change to resolve small desktop text. At deployment the decoder maintains a rolling attention window of approximately 16k tokens, retaining the initial instruction and resetting between tasks.

\paragraph{Optimization and checkpoint selection.}
We attach rank-16 LoRA adapters (6,815,744 trainable parameters) to the Q/K/V/O projections of the final 16 decoder layers of MiniCPM-o~4.5. We train from the base checkpoint in a single unified run over 3,118 continuous streams (Table~\ref{tab:data}) for four epochs on five RTX 5090 GPUs using AdamW \citep{adamw}, learning rate $10^{-4}$, and gradient norm clipping at 1. Each GPU processes one complete stream before gradient averaging. Selection on the 722 validation streams chooses \textbf{epoch three}, achieving a \textbf{96.1\%} free-running validation replay pass rate. That single frozen checkpoint is used across every offline and live evaluation.

\section{Live Evaluation Protocol}
\label{app:office}

\paragraph{Desktop environment and planner.}
All three arms run in AnyDive (Electron 45.7 on Linux X11, \href{https://github.com/jd-opensource/AnyDive/tree/a28feb8ffe4f69cf31aec119ef94d5955e03fdb5}{revision \texttt{a28feb8}}) with the same \texttt{deepseek-v4.1-flash-1214} planning service, tool schema, client preferences, and 500\,ms capture clock. The \bridge{} controller runs on a single RTX 5090 GPU. We remove arbitrary short task deadlines (16\,s / 45\,s) and extra request/action caps, permit up to 180\,s per cloud API call with automatic transient-error retry, decouple user-update timing from the first API transmission, and verify window focus prior to task submission.

\paragraph{Three-arm execution semantics.}
\emph{AnyDive} runs the official production AnyDive Pilot loop, conservatively pacing asynchronous planner invocations via its built-in rules. \emph{High-Speed Async} lifts those rule-based constraints and dispatches concurrent planner calls at the fixed 2\,Hz (500\,ms) capture rate. \emph{\bridge{}} interposes our frozen duplex controller and versioned execution gate, paired with first-request pass-through and a 15\,s host safety fallback (for both idle waiting and in-flight refresh; ablated against a tighter 4\,s fallback in Table~\ref{tab:live}).

\paragraph{Task suites and verification.}
The 92 live tasks comprise 52 OSWorld file-monitoring tasks (26 document/slide/spreadsheet pairs across 13 silent, 7 switch, and 6 confirmation pairs), 30 SQA table-monitoring tasks (12 switch pairs plus 6 confirmations), and 10 Claws Mail retrieval tasks (scikit-learn release notes with 1.75--5.25\,s POP3 delays and temporary errors on five tasks). Export monitoring verifies displayed filename and size against independent folder readback; mail retrieval verifies the reported PR number against OCR readback of the open message. During post-run auditing, one mail task (Task 90) exhibited a startup focus race where AnyDive's input bar stole focus from Claws Mail before command submission; we fixed pre-submission focus verification and retested all three arms on Task 90 under identical budgets, preserving both initial and verified records.

%% file: diagnostics.tex
\section{Detailed Workday-50 and Live Breakdown}
\label{app:diagnostics}

\paragraph{Workday-50 official replay breakdown.}
Table~\ref{tab:workday_detail} reports the complete metric breakdown of our frozen \bridge{} controller (3,118 training streams, constrained single-letter outputs) across all 206 official Workday-50 replays without a cloud planner or host fallback.

\begin{table}[h]
\centering
\caption{Workday-50 official replay breakdown (206 streams, no cloud planner, no host fallback).}
\label{tab:workday_detail}
\small
\begin{tabular*}{\columnwidth}{@{\extracolsep{\fill}}lrr@{}}
\toprule
Workday-50 Metric & Count & \textbf{Rate} \\
\midrule
Initial task call & 50/50 & \textbf{100.0\%} \\
Silent during mail loading & 90/90 & \textbf{100.0\%} \\
Equal-length visual reversal & 10/10 & \textbf{100.0\%} \\
Pause handling & 8/8 & \textbf{100.0\%} \\
Natural-language auth pairs & 28/36 & \textbf{77.8\%} \\
Post-switch rescheduling & 25/31 & \textbf{80.6\%} \\
Crossed edit revocation & 49/50 & \textbf{98.0\%} \\
Four-way auth + rescheduling & 23/25 & \textbf{92.0\%} \\
Invalid controller outputs & 0 & \textbf{0.0\%} \\
\bottomrule
\end{tabular*}
\end{table}

\paragraph{Fallback ablation and request-source breakdown.}
Table~\ref{tab:fallback_ablation} decomposes every outgoing planner request across the 92 live tasks under the tighter 4\,s fallback versus our default 15\,s fallback. Relaxing the fallback timer reduces host-triggered requests by \textbf{95.4\%} (701 $\to$ 32; 47.6\% $\to$ 4.6\% of total traffic), while total API calls drop by 52.7\% (1,473 $\to$ 696), matched-success calls drop by 57.2\% (521 $\to$ 223), publish-to-delivery median latency improves from 3.17\,s to \textbf{1.87\,s}, and overall completion rises from 90.2\% (83/92) to \textbf{95.7\%} (88/92). Frame-by-frame auditing confirms zero instances where a target became visible, the controller finished deciding, and a missed call required fallback recovery. In each of the four remaining incomplete tasks (Tasks 30, 34, 46, and 50), 84 of 85 winning planner requests already showed the visible target, yet the upstream planner repeatedly requested further waits until exhausting Pilot's token budget.

\begin{table}[h]
\centering
\caption{Request-source breakdown across all 92 live tasks under 4\,s vs.\ 15\,s host safety fallback.}
\label{tab:fallback_ablation}
\small
\begin{tabular*}{\columnwidth}{@{\extracolsep{\fill}}lrr@{}}
\toprule
Request Source & 4\,s Fallback & \textbf{15\,s Default} \\
\midrule
First-request pass-through & 92 & 92 \\
Controller active \call{} & 548 & 475 \\
Controller delayed \call{} & 132 & 97 \\
Host silent fallback & 534 & \textbf{14} \\
Host in-flight refresh & 167 & \textbf{18} \\
\midrule
\textbf{Total API requests} & 1,473 & \textbf{696} \\
\textbf{Host fallback share} & 47.6\% & \textbf{4.6\%} \\
\bottomrule
\end{tabular*}
\end{table}